\documentclass[11pt]{article}

\usepackage[preprint]{acl}

\usepackage{times}
\usepackage{latexsym}
\usepackage[T1]{fontenc}
\usepackage[utf8]{inputenc}
\usepackage{microtype}
\usepackage{inconsolata}
\usepackage{graphicx}
\graphicspath{{figures/}{./}}
\usepackage{booktabs}
\usepackage{amsmath}
\usepackage{textcomp}
\usepackage{array}
\usepackage{tabularx}
\usepackage{placeins}

\newlength{\abtmp}
\newlength{\abwC}\newlength{\abwD}\newlength{\abwE}
\newlength{\abwF}\newlength{\abwG}\newlength{\abwH}
\newcommand{\abfit}[3]{\settowidth{#1}{#2}\settowidth{\abtmp}{#3}%
  \ifdim\abtmp>#1\setlength{#1}{\abtmp}\fi\addtolength{#1}{1pt}}

\renewcommand\outauthor{%
  \begin{tabular}[t]{c}
    \bfseries Philipp Schwartenbeck \quad Ke Tran \quad Srivani Kambhampati \\
    \bfseries Adri\`{a} de Gispert \quad Felix Hieber \\[0.4ex]
    Amazon AGI \\
    \small\texttt{\{pspck, trnke, srkambh, agispert, fhieber\}@amazon.com}
  \end{tabular}}

\title{Branch where it Matters: Adaptive Beam Search for Efficient Agentic Search}

\begin{document}
\maketitle
\begin{abstract}
Efficient agentic search matters as web answer tools and deep-research assistants interleave reasoning with tool calls on complex search problems. Test-time scaling methods such as beam search raise agent accuracy by spending more inference compute to explore candidate actions at every turn. In agentic search this is costly, because each candidate can issue its own tool calls and grow a long trajectory. Much of this cost is wasted: models repeat themselves, so different trajectories often follow similar paths and take near-identical actions. The challenge is to scale inference while keeping costs low. We propose \emph{adaptive beam search}, which allocates compute adaptively where it is needed. We compare different variants of adaptive beam search across a range of search benchmarks and models, and find that Generate-to-Target, a method that samples candidates until a diversity criterion is satisfied, matches standard beam search at 0.2x of its tokens. Adding one self-verification branch at the first obtained answer raises accuracy significantly and matches Best-of-N (BoN) with the same verification, up to N=5, at about a third of its tokens. Together, this provides a framework for tree-search algorithms that are efficient, diverse and accurate.
\end{abstract}

\section{Introduction}
\label{sec:1}

Agentic search agents interleave reasoning with tool calls, such as web searches, page visits and code execution, in trajectories that often incorporate hundreds of turns. They are the core of widely used web answer tools, deep-research assistants and other systems that handle open questions, and hence it is a central goal to optimize their accuracy while managing their costs.

Besides model training, test-time scaling (TTS) is the common way to raise accuracy. Parallel sampling with a majority vote \citep{wang2022,brown2024} and step-level search such as beam search both help, which is a natural candidate when turns contain planning and reasoning steps in addition to retrieval. Beam search is expensive, however: every trajectory issues its own tool calls and has its own growing context. Standard beam search with three beams and four samples per turn makes 12 model calls at every step, and often runs more turns than a single rollout and re-reads longer contexts. A key question is therefore to find beam search algorithms that reduce cost but retain the accuracy uplift.

The main lever for saving costs is the fact that trajectories from Large Language Models (LLMs) are highly repetitive. When sampling several times, candidates often call the same tools with the same queries, and consequently follow the same trajectories. In standard beam search, up to 58\% of a turn's candidate tool calls repeat another candidate of the same turn (Section~\ref{sec:past}). We address this issue with \emph{adaptive beam search}, which keeps the beam's structure but allocates width and depth flexibly. We study four variants of adaptive beam search, one from each of four families: \emph{Cluster-Keep}, which changes the beam's width based on how strongly the candidates of a turn agree; \emph{Consensus-Skip}, which keeps only the largest cluster of candidates when there is one dominant cluster, picking the majority opinion going forward; \emph{Deduplicate-per-Cluster}, which keeps one candidate per cluster of near-identical candidates; and \emph{Generate-to-Target}, which samples candidates until the pool holds enough distinct actions. We test them against standard beam search and alternative TTS approaches on HLE, BrowseComp, GAIA and SimpleQA with Qwen3.5-397B as an open model and gpt-5.5 as a closed model, and the leading variants also with Qwen3.5-35B.

We further find that one additional verification branch at the end of a rollout significantly uplifts the accuracy of Generate-to-Target. \emph{Verify-before-finish} waits until the first rollout provides an answer and then branches into one check that tests the answer with the agent's tools. The \emph{combined} variant adds that check to Generate-to-Target. On a set of left-out data, the combined variant exceeds standard beam and plain best-of-5 at a fraction of their costs, and the single rollout. In some conditions, it exceeds standard beam by up to +11 points at no more than 0.15x of its tokens. The combined variant matches best-of-N with verification (strictest baseline) up to N=5, at about a third of its tokens, Section~\ref{sec:bon}.

Our contributions are the following:

\begin{itemize}
\item We define adaptive beam search for agentic search and compare four variants against standard beam search across four agentic search benchmarks and various open- and closed-weights models, under one selection rule.
\item We provide evidence that standard beam search uplifts single rollout performance, most on reasoning-heavy questions, Section~\ref{sec:sb}.
\item We find that Generate-to-Target matches standard beam at a fraction of its tokens, Section~\ref{sec:4}.
\item To improve on accuracy in addition to token efficiency, we develop \textit{verify-before-finish}. A single verification branch at the answer boosts the accuracy of Generate-to-Target, exceeding standard beam, single rollout and plain best-of-5, Section~\ref{sec:5}.
\item We measure repeats against earlier turns. We find that they are common for Qwen3.5-397B and much less common for gpt-5.5, and more common in standard than in adaptive beam search. A controller that also deduplicates against the past of the search tree would cut much of Qwen3.5-397B's budget, Section~\ref{sec:past}.
\end{itemize}

\section{Related Work}
\label{sec:8}

Several adaptive-search methods use diversity among candidates to adapt computation, from parallel sampling with early stopping \citep{aggarwal2023} to tree-search variants and step-level voting in web agents \citep{lee2026catts}. The Vendi score \citep{friedman2023} is often used to measure this diversity. Verifier-guided search uses a process reward model to score intermediate steps \citep{lightman2023}, and for search agents a trained value model can rank candidate actions before any of them is executed \citep{zhou2026seer}. Our work differs in two ways: we apply these ideas to the turns of an agentic search beam that keeps several live trajectories, and we branch once at the answer, inside the search, rather than scoring every turn or verifying the answers of finished runs \citep{zeng2025asym}.

Allocating inference compute per question can be worth more than a larger model \citep{snell2024}, and repeated sampling keeps raising the share of questions with a correct sample while majority voting plateaus \citep{brown2024}. Self-consistency votes over sampled reasoning paths \citep{wang2022}, and adaptive consistency stops sampling once the leading answer is likely to stay ahead \citep{aggarwal2023}; our best-of-N baselines are self-consistency over agent rollouts. Tree of Thoughts searches over intermediate reasoning states \citep{yao2023tot}, and tree search has been applied to web and tool-using agents \citep{zhou2023lats,koh2024tree}. Seer selects each next action by learned lookahead rather than keeping several live trajectories \citep{zhou2026seer}. Importantly, previous work highlights the deficiency of turn-level selectors in beam search, particularly selection based on perplexity, a common default in beam search \citep{dalal2026}. Our variants instead set the width adaptively, based on compute demands. Diverse and stochastic beam search add variety during decoding \citep{vijayakumar2016,kool2019}, the Vendi score measures the effective number of distinct items in a set \citep{friedman2023}, and CATTS uses disagreement among an agent step's sampled actions to decide when to select again \citep{lee2026catts}. Process reward models score intermediate steps \citep{lightman2023}, and \citet{zeng2025asym} verify the final answers of independent runs with a search agent. In contrast, we branch once, at the first answer inside the search, with no trained verifier. Early-exit methods decide when to stop \citep{schuster2022,xu2026b}, whereas our variants decide where to branch.

\section{Method}
\label{sec:2}

An agent answers a question in \emph{turns}. In each turn the model reasons and then takes one action: it calls a tool or gives a final answer. The tools are a web search, a page visit with in-page search and scrolling, a lookup of archived versions of a page, a code tool and an image tool. The tool's output is appended to the context. A \emph{trajectory} is the sequence of turns up to a final answer.

We view agentic search as a \emph{branching problem}. At each turn, the agent decides how many continuations to sample from a live trajectory, which continuations to keep, and when to stop. When the search ends, a selection rule picks one answer from a finished trajectory. A single rollout never branches. Best-of-N branches N ways at the start and runs each rollout to the end. Standard beam search branches by a fixed factor at every turn. By default it keeps $w=3$ live trajectories and samples $k=4$ continuations from each trajectory at every turn, pruning it down to $w$ before moving on. At turn $t$ the beam holds a set $B_t$ of live trajectories $h_i$. A candidate $c$ is one sampled turn: reasoning followed by an action $(u_c, x_c)$, a tool $u_c$ with arguments $x_c$. With $\pi$ the agent's model, standard beam samples $k$ continuations per live trajectory,
\begin{equation}
\mathcal{C}_t=\{c_{ij}\sim\pi(\cdot\mid h_i)\}_{h_i\in B_t,\ j\le k},
\end{equation}
and keeps $w$ of them based on a selection technique (used here: random or perplexity-based), $B_{t+1}\subseteq\mathcal{C}_t$ with $|B_{t+1}|=w$.

Adaptive beam search also keeps $w=3$ live trajectories by default, but it sets the width and the depth of each turn adaptively. To do so, candidates undergo a clustering mechanism. Every turn results in a tool call or a final answer per candidate. Different tool calls are always counted as distinct actions. For the same tool call, we assess the similarity of the arguments. Two candidates fall in one cluster when they call the same tool with similar arguments. We measure similarity by the cosine between embeddings of the tool's arguments,
\begin{equation}
s(c,c')=\mathbf{1}[u_c=u_{c'}]\,\max\{0,\cos(\phi_c,\phi_{c'})\},
\end{equation}
where $\phi_c$ hashes the character 3- to 5-grams of $x_c$ into 4,096 dimensions; for page visits and archive lookups, $s(c,c')=\mathbf{1}[\mathrm{url}(x_c)=\mathrm{url}(x_{c'})]$. The clusters $\mathcal{K}(\mathcal{C})$ of a pool $\mathcal{C}$ are the connected components of the graph that links $c$ and $c'$ when $s(c,c')\ge\theta$, with $\theta=0.78$ (determined via a hyperparameter tuning step). With $K_{(1)}$ and $K_{(2)}$ the two largest clusters of $\mathcal{C}_t$, the gap between them is
\begin{equation}
g_t=\frac{|K_{(1)}|-|K_{(2)}|}{|\mathcal{C}_t|},
\end{equation}
and a turn is \emph{dominated} by the first cluster when $g_t\ge\tau$. In some variants, we use the \emph{Vendi score} of the candidate pool \citep{friedman2023}, which measures the effective number of distinct candidates,
\begin{equation}
\mathrm{VS}(\mathcal{C})=\exp\Big(-\sum_{i=1}^{n}\lambda_i\log\lambda_i\Big),
\end{equation}
where $\lambda_1,\dots,\lambda_n$ are the eigenvalues of $S/n$, $S_{ij}=s(c_i,c_j)$ and $n=|\mathcal{C}|$; it runs from 1, when all candidates are alike, to $n$, when all are distinct.

We study four families of adaptive beam search. In every family the beam adapts to the current turn's candidates.

\begin{itemize}
\item \textbf{Adaptive width.} The number of candidates kept at every turn changes with the gap between the two largest clusters, as a share of the turn's candidates. When the gap reaches a threshold $\tau$, the turn is dominated by one action and the beam narrows. When the candidates disagree, the beam widens. \textit{Cluster-Keep}, the variant we report, keeps one candidate per cluster of $\mathcal{C}_t$ on a turn that completes two consecutive dominated turns ($g_{t-1}\ge\tau$ and $g_t\ge\tau$), after which the count restarts, and $w$ candidates otherwise.
\item \textbf{Consensus.} When the gap reaches $\tau$ for two consecutive turns, the beam keeps only members of the largest cluster for the next turn, $B_{t+1}\subseteq K_{(1)}$ with $|B_{t+1}|=\min(w,|K_{(1)}|)$, called \textit{Consensus-Skip}.
\item \textbf{Deduplication.} We use embedding based clustering, and keep one representative per cluster. \textit{Deduplicate-per-Cluster} keeps one representative with no cap on kept candidates beyond the pool: with a pool $P_t\subseteq\mathcal{C}_t$ of $m$ candidates drawn at random, it keeps $|B_{t+1}|=|\mathcal{K}(P_t)|$ candidates.
\item \textbf{Diverse generation.} The turn samples candidates in rounds until the pool holds enough distinct actions, and keeps one candidate per cluster. \textit{Generate-to-Target}, the variant we focus on below, samples one child per live trajectory per round and stops once the Vendi score reaches 1.5 (roughly, the pool holds at least two distinct candidates) or after five rounds:
\begin{equation}
\mathcal{C}_t^{(r)}=\mathcal{C}_t^{(r-1)}\cup\{c_{ir}\sim\pi(\cdot\mid h_i)\}_{h_i\in B_t},
\end{equation}
for rounds $r=1,\dots,R$, with $\mathcal{C}_t^{(0)}=\emptyset$; children that give a final answer leave the pool. Sampling stops at the first round $r^*$ with $\mathrm{VS}(\mathcal{C}_t^{(r^*)})\ge V^*$, or at $r^*=R$, and $B_{t+1}$ holds one candidate per cluster of $\mathcal{C}_t^{(r^*)}$, with $V^*=1.5$ and $R=5$.
\end{itemize}

The main text reports one variant per family, the one with the highest pooled accuracy on the development set: Cluster-Keep, Consensus-Skip, Deduplicate-per-Cluster and Generate-to-Target. Appendix~\ref{app:A} gives each variant's settings and the further variants of each family.

\emph{Verify-before-finish} is an additional branching strategy that stops the search at the first answer that emerges, and opens a single verification branch, which tests that answer with the agent's tools. The result either confirms or corrects the answer, and consequently either the verified answer or the correction is provided as final answer. Note that \emph{verify-before-finish} combines two principles: a winner-takes-all principle and self-verification. The \emph{combined} variant runs Generate-to-Target until the first answer and then branches once into verify-before-finish.

\begin{figure*}[t]
\centering
\includegraphics[width=0.85\textwidth]{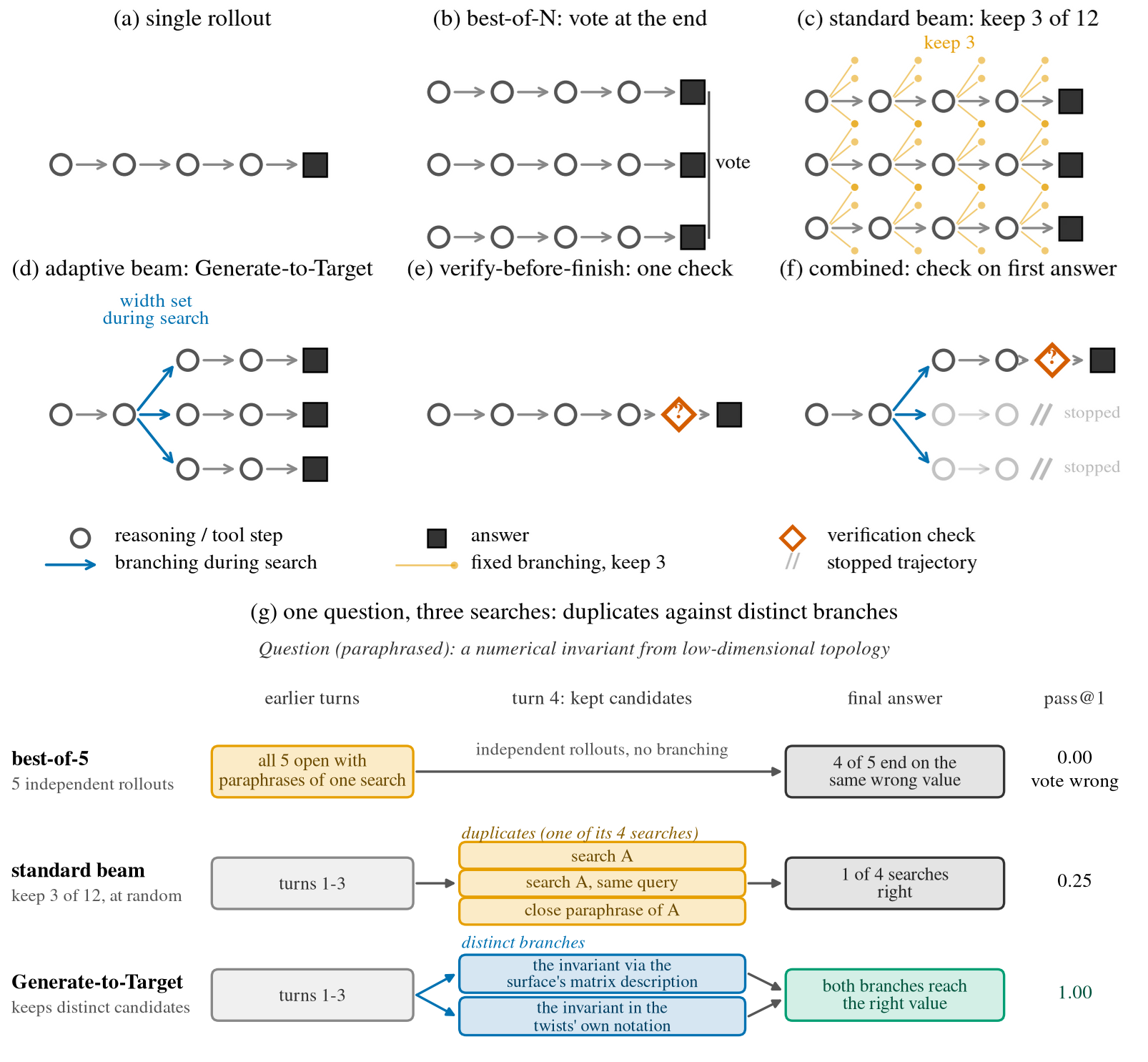}
\caption{(a)--(f) Branching of the main variants along one agent trajectory. (g) Illustration of the difference in trajectories between best-of-N, standard beam, and Generate-to-Target.}
\label{fig:1}
\end{figure*}

Figure~\ref{fig:1} sketches where the main variants branch along one trajectory.

\section{Experimental setup}
\label{sec:3}

We evaluate on four benchmarks that emphasize different parts of agentic search. \textbf{HLE} \citep{phan2025} holds expert-written questions across many fields and needs multi-step reasoning. \textbf{BrowseComp} \citep{wei2025bc} holds questions whose answers are hard to find but easy to check, so difficulty lies in persistent browsing and successful retrieval. \textbf{GAIA} \citep{mialon2023} has questions across three difficulty levels that mix browsing, file handling and reasoning. \textbf{SimpleQA} \citep{wei2024sqa} has short factual questions and sits near the ceiling, so it serves as a check that no variant loses accuracy on easy questions. Appendix~\ref{app:C} gives the question sets with their sizes, the sampling details and the agent's tool list.

We use two main models. Qwen3.5-397B is an open model, and gpt-5.5 is a closed model. A smaller open model, Qwen3.5-35B, runs the leading variant Generate-to-Target and the verification variants on the development questions, with the same settings as for Qwen3.5-397B. The search budget per rollout is capped by time and by turn count.

We define a \emph{development set} drawn from all four benchmarks for hyperparameter tuning and for selecting the best variant of each family. For independent tests of their performance in other experiments, we also use a second development set where appropriate. The main results use separate HLE and BrowseComp test sets (Appendix~\ref{app:C.0}).

Every variant picks its final answer by the same majority vote over the same answer key. For a multiple-choice question the key is the option letter; otherwise it is the normalized final answer statement. With $F$ the finished candidates of a search and $\kappa(c)$ the key of candidate $c$'s answer, the pick is $\hat y=\arg\max_y\sum_{c\in F}\mathbf{1}[\kappa(c)=y]$. Best-of-N is a vote over N single rollouts. A tied vote is scored as the mean accuracy of the tied answers, the expected accuracy of a random tie-break that does not look at the gold answer.

We report every effect as a paired difference in points, with a 95\% percentile bootstrap interval over questions, the number of questions, and the token ratio relative to the baseline on the same questions. Tokens are prompt plus completion tokens, summed over every model call, with benchmarks weighted equally when pooled. Accuracy is pass@1, the mean over a question's rollouts, with a missing answer scored as wrong. The grader is an LLM judge (gpt-5.6-luna), whose agreement rate on re-graded questions is 99.5\%.

\section{Results}
\label{sec:results}

We first compare standard beam search with a single rollout, then the four adaptive variants with standard beam, then verification branching and the comparison with best-of-N, and end with an offline analysis of repeats against earlier turns.

\subsection{Standard beam search}
\label{sec:sb}

Tree search TTS, with beam search as a less compute-heavy example that generates and prunes branches at every turn, is effective in hard yet solvable tasks, especially when they are reasoning heavy \citep{yao2023tot,hao2023,zhou2023lats,koh2024tree,snell2024}. We compare two variants of standard beam search that differ by how they prune candidates: random pruning and pruning by perplexity, which keeps the candidates the model is most certain of, those with the highest mean token log-probability. On the development set, pooled over the four benchmarks, the lead for random pruning over single rollout is +2.2 points for Qwen3.5-397B and +1.2 for gpt-5.5 (Table~\ref{tab:A1}). We see that in more difficult, reasoning-heavy tasks, the lead is stronger: on Qwen3.5-397B's HLE questions it is +5.8 points; on gpt-5.5's GAIA questions it is +3.1. Pruning by perplexity keeps the HLE advantage, +5.2 over single rollout. However, beam search is substantially more expensive, up to 25x the single rollout tokens. This underwrites the motivation for our approach: can we find a variant of beam search that spends compute adaptively and more efficiently, while maintaining the accuracy advantage? Note that for gpt-5.5, running on a managed platform, we cannot obtain log-probabilities for tokens and consequently no perplexity values. Thus, for consistency, we provide results for random pruning throughout the paper. Appendix~\ref{app:D} gives the results of perplexity-based pruning. None of the general paper conclusions are affected by the choice of the turn-level selector.

\subsection{Adaptive beam search}
\label{sec:4}

\begin{figure*}[t]
\centering
\includegraphics[width=\textwidth]{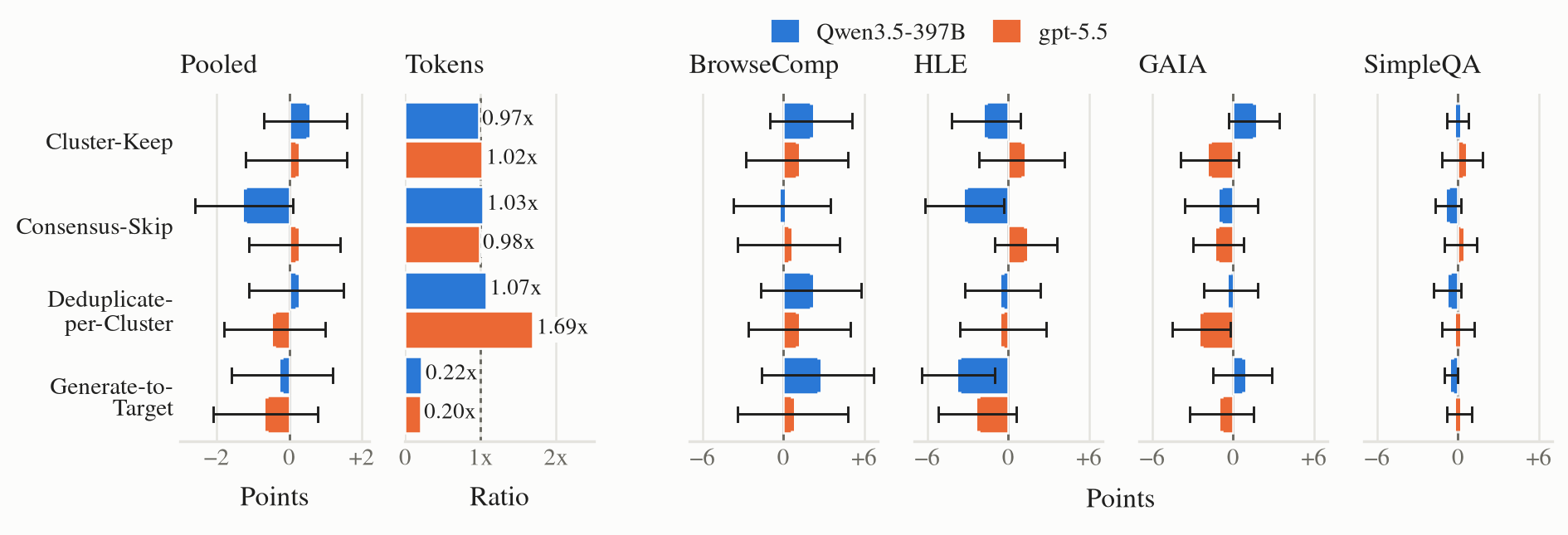}
\caption{The four adaptive-beam variants against standard beam on the development set, with five rollouts per question: pooled accuracy, tokens, and accuracy per benchmark. Accuracy differences are in points, paired per question, with 95\% bootstrap intervals; pooled values weight the four benchmarks equally. Tokens are the ratio of mean prompt plus completion tokens per question to standard beam's, every call counted, with standard beam at the dashed line. Each family is represented by its highest-accuracy variant.}
\label{fig:fam}
\end{figure*}

Figure~\ref{fig:fam} gives the four representatives of Section~\ref{sec:2} against standard beam on the development set. The four variants differ in cost far more than in pooled accuracy. Generate-to-Target spends about 0.2x of standard beam search tokens whilst matching it in accuracy. The other three adaptive families stay within standard beam's pooled accuracy, but show no significant token reduction: Cluster-Keep spends about 1.0x of standard beam's tokens, Consensus-Skip about 1.0x, and Deduplicate-per-Cluster 1.07x on Qwen3.5-397B and 1.69x on gpt-5.5, where keeping one candidate per cluster, with no cap, can leave more trajectories than standard beam.

What branching does on a single question is easiest to see in examples. Turn-level branching alone rarely wins through a new action. In 2 of the Qwen3.5-397B BrowseComp development questions, one Generate-to-Target branch searched for a specific candidate by name while all of standard beam's kept candidates ran paraphrases of one generic search, and only that branch reached the answer. Much more common is repetition and duplication: on 169 questions, standard beam ended wrong with a duplicate pair among its kept candidates. On 51 questions, best-of-5's five rollouts all opened with the same search and its vote was wrong.

Figure~\ref{fig:1}(g) follows one HLE question through the three searches on Qwen3.5-397B. All five rollouts of best-of-5 open with paraphrases of one search, four of them end on the same wrong value, and the vote picks it. At the fourth turn, one of standard beam's searches keeps the same query twice next to a close paraphrase, and only one of its four searches ends right. Generate-to-Target keeps two branches at that turn, which search for the quantity from two different descriptions, and both reach the right value. The duplication behind this example is common; a correct answer that only a distinct branch reaches is rare. Appendix~\ref{app:F} gives more examples and details.

\subsection{Verification branching}
\label{sec:5}

\begin{figure*}[t]
\centering
\includegraphics[width=\textwidth]{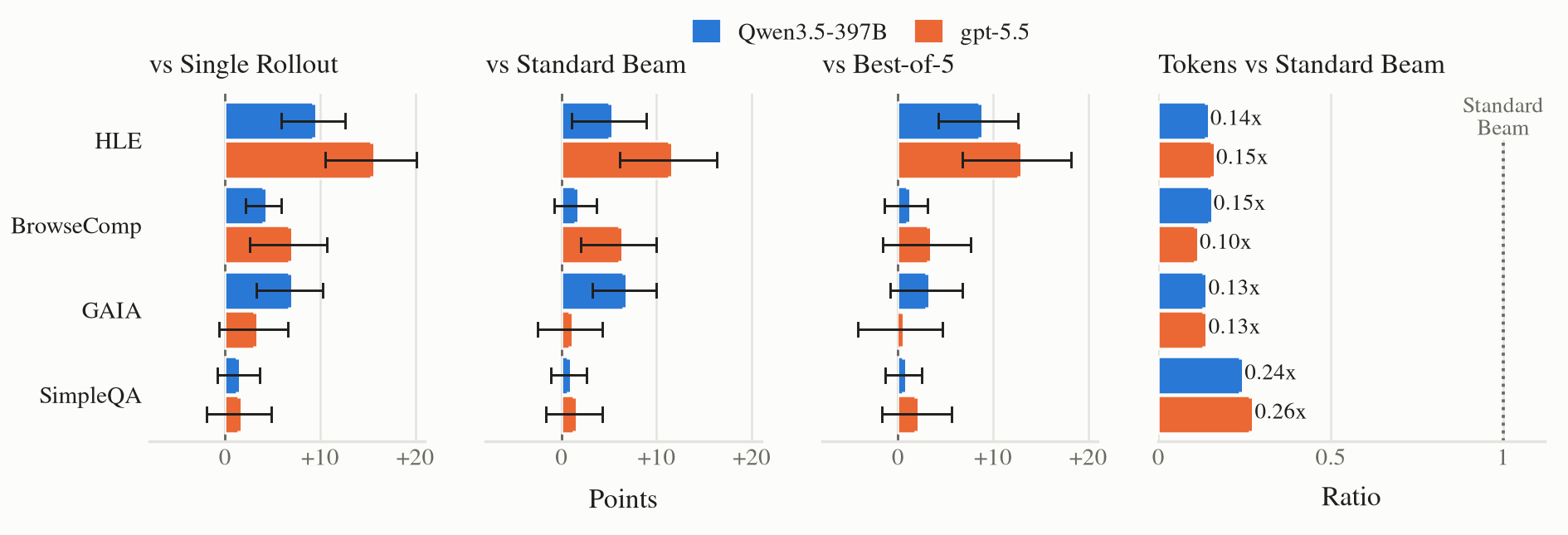}
\caption{The combined variant (i.e., \textit{verify-before-finish} on top of \textit{Generate-to-Target}) minus the single rollout, standard beam and plain best-of-5 per model and benchmark. Differences are in points, paired per question, with 95\% bootstrap intervals over 10,000 draws. Tokens are the combined variant's mean prompt plus completion tokens per question as a ratio to standard beam's, with standard beam at the dotted line.}
\label{fig:combbench}
\end{figure*}

We see that Generate-to-Target matches standard beam search at substantially decreased costs and stable accuracy. The token savings allow for a small extra cost of self-verification to test if this further uplifts accuracy. We test the \textit{combined variant}, Generate-to-Target plus one verification branch, against standard beam, the single rollout and plain best-of-5, a vote over five single rollouts, on a separate set of HLE and BrowseComp questions. On the questions that were never used in tuning, the combined variant leads standard beam and plain best-of-5 at a fraction of their tokens, and the single rollout at roughly 3x its tokens. The lead comes mainly from BrowseComp.

Figure~\ref{fig:combbench} compares the combined variant with the three baselines on the same questions per model and benchmark. The combined variant exceeds standard beam especially in HLE, at less than one fifth of its tokens.

On single questions, the combined variant sometimes reaches the right answer where every other method converges on a wrong one: on 12 of 300 gpt-5.5 HLE questions from both development sets it is right while Generate-to-Target, standard beam and best-of-5 are all wrong.

\subsection{Comparison with best-of-N}
\label{sec:6}
\label{sec:bon}

\begin{figure*}[t]
\centering
\includegraphics[width=\textwidth]{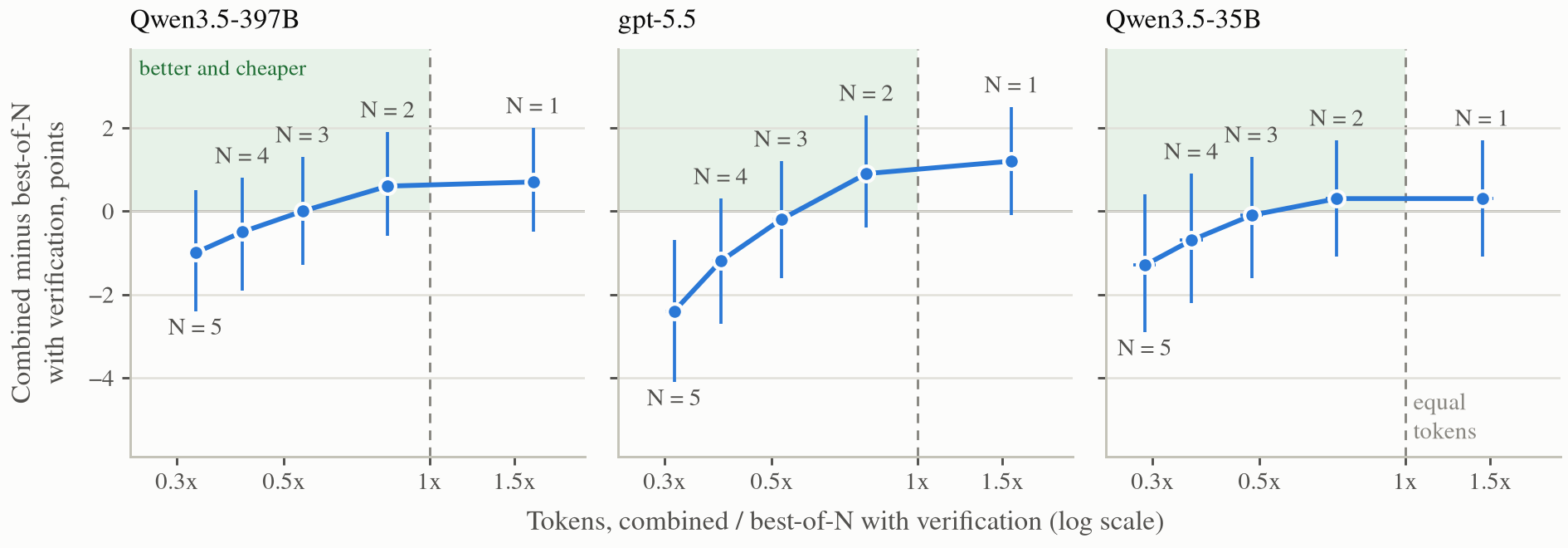}
\caption{The combined variant minus best-of-$N$ with verification, for $N$ from 1 to 5, against the combined variant's tokens as a multiple of best-of-$N$'s, one panel per model, pooled over the four benchmarks with equal weight. Bars are 95\% bootstrap intervals, paired per question for the difference and over questions for the token ratio. The solid line marks no difference, the dashed line equal tokens, and the token axis is logarithmic.}
\label{fig:bonk}
\end{figure*}

We now compare against baselines that spend about as much as standard beam. We run Generate-to-Target as a majority vote over $N$ of its own searches, with $N$ chosen so that the vote spends about standard beam's tokens or fewer.

When spending about as much as standard beam's budget, as a majority vote over about five of its own searches, Generate-to-Target without verification leads standard beam on the development questions. Generate-to-Target with verify-before-finish, run three times with a majority vote over the three answers to roughly match standard beam's allowance, leads standard beam by 4--7 points, at about 0.4x of standard beam's tokens.

We also compare the \textit{combined} version with best-of-N using the same verification branching. Best-of-N with verification runs N verify-before-finish rollouts and takes a majority vote over their answers, so it costs about Nx one rollout. Figure~\ref{fig:bonk} compares the combined variant with best-of-N with verification for N from 1 to 5. At about 0.8x of the tokens of best-of-2 with verification, the combined variant is ahead by up to one percentage point on all three models. On the two Qwen models, the combined variant stays within about one percentage point of best-of-5 with verification, at about a third of its tokens. On gpt-5.5, the combined variant stays within about one percentage point of best-of-4 with verification. Appendix~\ref{app:E} gives the values behind this comparison and the one in Section~\ref{sec:5}. Appendix~\ref{app:I} gives the question types in which Generate-to-Target leads the single rollout or best-of-5. Together, this implies that the combined variant of Generate-to-Target with verify-before-finish matches the performance of best-of-N with verification up to N=5 at about a third of its tokens.

\subsection{History-aware deduplication}
\label{sec:past}

We have focused on beam search, an effective yet comparatively simple variant of tree-based methods. The full potential of tree search is likely only realized once a method can search along its own or other branches, including past and possibly also future candidates, before deciding where to allocate compute. Testing such variants in a live setting goes beyond the scope of the present paper, but we can test and motivate the likely benefit of such history-aware methods offline.

We test the benefit of comparing candidates at a given turn with earlier turns in the trajectories generated in the experiments above, on their BrowseComp and HLE trees (Table~\ref{tab:past}). We find that repeats against the past are model dependent: in standard beam, 50.9 percent of Qwen3.5-397B's BrowseComp candidates repeat a candidate of an earlier turn, against 23.3 percent on gpt-5.5, and most of these repeats fall in the recent past. Generate-to-Target reduces repeats within a turn (before deduplicating) from 57.9 to 25.2 percent and across turns from 50.9 to 35.8 percent, against standard beam on Qwen3.5-397B's BrowseComp.

A controller that also compares candidates with the past would therefore cut much of Qwen3.5-397B's budget: keeping one candidate per cluster within the current or an earlier turn removes 70.8 percent of its standard-beam candidates on BrowseComp. However, dropping the calls that repeat the previous turn puts up to 10.4 points of its pass@1 at risk in standard beam, so pruning duplicates at stable accuracy is an important topic for future research.

\section{Conclusion}
\label{sec:9}

Adaptive beam search keeps the structure of standard beam search and adjusts its width and depth flexibly. When comparing four variants of adaptive beam search, we found that the key differentiator was in token cost rather than accuracy. Generate-to-Target, the strongest variant, matches standard beam within one point at 0.20x of its tokens. A single verification branch at the answer lifts accuracy further. The combined variant exceeds standard beam, the single rollout and plain best-of-5 on left-out data, and it matches best-of-N with verification up to N=5 at about a third of its tokens. Repeats of earlier turns, common for Qwen3.5-397B and much less common for gpt-5.5, leave further savings for a controller that also deduplicates against the past; future work will integrate such deduplication and assess its benefits in relation to its additional compute costs. Together, these results provide a promising avenue for creating tree-search algorithms that are efficient and diverse and yet accurate.

\section*{Limitations}

We use two complementary approaches for serving the models. In the first, we serve open models on a self-hosted vLLM cluster. These expose token-level confidence values, which can be used for candidate selection in standard beam search. In the second, we use a commercial managed-inference platform with production-like elastic serving that provides reliable token-cost measurements. We use it to measure deployment cost and to confirm the accuracy findings on a realistic serving platform. The managed platform, however, does not expose token-level confidence through its standard interface. To keep results consistent, we use random pruning in standard beam search on every model. As reported in the paper and Appendix, we find that perplexity-based pruning does not elevate standard beam search accuracy substantially, but we may gain up to 4.1 percentage points in accuracy in some benchmarks. We report those effects for the self-hosted models in Appendix~\ref{app:D.4}, but none of our general findings are affected by this change.

Without verification, plain best-of-5 is ahead of Generate-to-Target on some benchmarks, such as BrowseComp and GAIA (Table~\ref{tab:4}), particularly in the easy questions (see Appendix~\ref{app:I}). Independent rollouts likely reach more distinct sources, which matters most in easier retrieval-dominant rather than reasoning-heavy tasks. With one verification branch, the combined variant is ahead of plain best-of-5 on both benchmarks.

The agent harness is not optimized for state-of-the-art accuracy on the benchmarks. It is one generic configuration, with the same tools and budgets across benchmarks and models, so that the search methods are compared under the same conditions. The settings are not designed to reach SOTA performance, as evidenced e.g. in the comparatively low BrowseComp scores of up to 30\% compared to >90\% of the most performant frontier models. Instead, they were designed to allow for unbiased relative comparisons between the different variants.

Our current implementation only operates on the turn-level, and does not take past or future branches into account. Section~\ref{sec:past} shows that repeats of earlier turns are common for Qwen3.5-397B and much less common for gpt-5.5; future work will integrate deduplication against the past and assess its benefits in relation to its additional compute costs.

\bibliography{custom}

\begin{thebibliography}{22}
\providecommand{\natexlab}[1]{#1}

\bibitem[{Aggarwal et~al.(2023)Aggarwal, Madaan, Yang, and
  Mausam}]{aggarwal2023}
Pranjal Aggarwal, Aman Madaan, Yiming Yang, and Mausam. 2023.
\newblock Let's sample step by step: Adaptive-consistency for efficient
  reasoning and coding with {LLM}s.
\newblock In \emph{Proceedings of the 2023 Conference on Empirical Methods in
  Natural Language Processing (EMNLP)}.

\bibitem[{Brown et~al.(2024)Brown, Juravsky, Ehrlich, Clark, Le, R{\'e}, and
  Mirhoseini}]{brown2024}
Bradley Brown, Jordan Juravsky, Ryan Ehrlich, Ronald Clark, Quoc~V. Le,
  Christopher R{\'e}, and Azalia Mirhoseini. 2024.
\newblock Large language monkeys: Scaling inference compute with repeated
  sampling.
\newblock \emph{arXiv preprint arXiv:2407.21787}.

\bibitem[{Dalal et~al.(2026)Dalal, Hallak, Chechik, and Ziser}]{dalal2026}
Gal Dalal, Assaf Hallak, Gal Chechik, and Yftah Ziser. 2026.
\newblock More test-time compute can hurt: Overestimation bias in {LLM} beam
  search.
\newblock \emph{arXiv preprint arXiv:2603.15377}.

\bibitem[{Friedman and Dieng(2023)}]{friedman2023}
Dan Friedman and Adji~Bousso Dieng. 2023.
\newblock The vendi score: A diversity evaluation metric for machine learning.
\newblock \emph{Transactions on Machine Learning Research (TMLR)}.

\bibitem[{Hao et~al.(2023)Hao, Gu, Ma, Hong, Wang, Wang, and Hu}]{hao2023}
Shibo Hao, Yi~Gu, Haodi Ma, Joshua~Jiahua Hong, Zhen Wang, Daisy~Zhe Wang, and
  Zhiting Hu. 2023.
\newblock Reasoning with language model is planning with world model.
\newblock \emph{arXiv preprint arXiv:2305.14992}.
\newblock EMNLP 2023.

\bibitem[{Koh et~al.(2024)Koh, McAleer, Fried, and Salakhutdinov}]{koh2024tree}
Jing~Yu Koh, Stephen McAleer, Daniel Fried, and Ruslan Salakhutdinov. 2024.
\newblock Tree search for language model agents.
\newblock \emph{arXiv preprint arXiv:2407.01476}.

\bibitem[{Kool et~al.(2019)Kool, van Hoof, and Welling}]{kool2019}
Wouter Kool, Herke van Hoof, and Max Welling. 2019.
\newblock Stochastic beams and where to find them: The {G}umbel-top-k trick for
  sampling sequences without replacement.
\newblock In \emph{Proceedings of the 36th International Conference on Machine
  Learning (ICML)}.

\bibitem[{Lee et~al.(2026)Lee, Erdogan, John, Krishnapillai, Mahoney, Keutzer,
  and Gholami}]{lee2026catts}
Nicholas Lee, Lutfi~Eren Erdogan, Chris~Joseph John, Surya Krishnapillai,
  Michael~W. Mahoney, Kurt Keutzer, and Amir Gholami. 2026.
\newblock Agentic test-time scaling for {WebAgents}.
\newblock \emph{arXiv preprint arXiv:2602.12276}.

\bibitem[{Lightman et~al.(2023)Lightman, Kosaraju, Burda, Edwards, Baker, Lee,
  Leike, Schulman, Sutskever, and Cobbe}]{lightman2023}
Hunter Lightman, Vineet Kosaraju, Yura Burda, Harri Edwards, Bowen Baker, Teddy
  Lee, Jan Leike, John Schulman, Ilya Sutskever, and Karl Cobbe. 2023.
\newblock Let's verify step by step.
\newblock \emph{arXiv preprint arXiv:2305.20050}.

\bibitem[{Mialon et~al.(2023)Mialon, Fourrier, Swift, Wolf, LeCun, and
  Scialom}]{mialon2023}
Gr{\'e}goire Mialon, Cl{\'e}mentine Fourrier, Craig Swift, Thomas Wolf, Yann
  LeCun, and Thomas Scialom. 2023.
\newblock {GAIA}: A benchmark for general {AI} assistants.
\newblock \emph{arXiv preprint arXiv:2311.12983}.

\bibitem[{Phan et~al.(2025)}]{phan2025}
Long Phan et~al. 2025.
\newblock Humanity's last exam.
\newblock \emph{arXiv preprint arXiv:2501.14249}.

\bibitem[{Schuster et~al.(2022)Schuster, Fisch, Gupta, Dehghani, Bahri, Tran,
  Tay, and Metzler}]{schuster2022}
Tal Schuster, Adam Fisch, Jai Gupta, Mostafa Dehghani, Dara Bahri, Vinh~Q.
  Tran, Yi~Tay, and Donald Metzler. 2022.
\newblock Confident adaptive language modeling.
\newblock In \emph{NeurIPS 2022}.
\newblock ArXiv:2207.07061.

\bibitem[{Snell et~al.(2024)Snell, Lee, Xu, and Kumar}]{snell2024}
Charlie Snell, Jaehoon Lee, Kelvin Xu, and Aviral Kumar. 2024.
\newblock Scaling {LLM} test-time compute optimally can be more effective than
  scaling model parameters.
\newblock \emph{arXiv preprint arXiv:2408.03314}.

\bibitem[{Vijayakumar et~al.(2016)Vijayakumar, Cogswell, Selvaraju, Sun, Lee,
  Crandall, and Batra}]{vijayakumar2016}
Ashwin~K. Vijayakumar, Michael Cogswell, Ramprasaath~R. Selvaraju, Qing Sun,
  Stefan Lee, David Crandall, and Dhruv Batra. 2016.
\newblock Diverse beam search: Decoding diverse solutions from neural sequence
  models.
\newblock \emph{arXiv preprint arXiv:1610.02424}.

\bibitem[{Wang et~al.(2022)Wang, Wei, Schuurmans, Le, Chi, Narang, Chowdhery,
  and Zhou}]{wang2022}
Xuezhi Wang, Jason Wei, Dale Schuurmans, Quoc Le, Ed~Chi, Sharan Narang,
  Aakanksha Chowdhery, and Denny Zhou. 2022.
\newblock Self-consistency improves chain of thought reasoning in language
  models.
\newblock \emph{arXiv preprint arXiv:2203.11171}.

\bibitem[{Wei et~al.(2024)Wei, Karina, Chung, Jiao, Papay, Glaese, Schulman,
  and Fedus}]{wei2024sqa}
Jason Wei, Nguyen Karina, Hyung~Won Chung, Yunxin~Joy Jiao, Spencer Papay,
  Amelia Glaese, John Schulman, and William Fedus. 2024.
\newblock Measuring short-form factuality in large language models.
\newblock \emph{arXiv preprint arXiv:2411.04368}.

\bibitem[{Wei et~al.(2025)Wei, Sun, Papay, McKinney, Han, Fulford, Chung,
  Passos, Fedus, and Glaese}]{wei2025bc}
Jason Wei, Zhiqing Sun, Spencer Papay, Scott McKinney, Jeffrey Han, Isa
  Fulford, Hyung~Won Chung, Alex~Tachard Passos, William Fedus, and Amelia
  Glaese. 2025.
\newblock {BrowseComp}: A simple yet challenging benchmark for browsing agents.
\newblock \emph{arXiv preprint arXiv:2504.12516}.

\bibitem[{Xu et~al.(2026)Xu, He, Lu, Sun, Li, Lam, and Hao}]{xu2026b}
Ting Xu, Xu~He, Yupu Lu, Jiankai Sun, Dong Li, Wai Lam, and Jianye Hao. 2026.
\newblock Unveiling the entropy dynamics of chain-of-thought reasoning.
\newblock \emph{arXiv preprint arXiv:2606.02020}.
\newblock ICML 2026.

\bibitem[{Yao et~al.(2023)Yao, Yu, Zhao, Shafran, Griffiths, Cao, and
  Narasimhan}]{yao2023tot}
Shunyu Yao, Dian Yu, Jeffrey Zhao, Izhak Shafran, Thomas~L. Griffiths, Yuan
  Cao, and Karthik Narasimhan. 2023.
\newblock {Tree of Thoughts}: Deliberate problem solving with large language
  models.
\newblock \emph{arXiv preprint arXiv:2305.10601}.
\newblock NeurIPS 2023.

\bibitem[{Zeng et~al.(2025)Zeng, He, Kuang, Li, and He}]{zeng2025asym}
Weihao Zeng, Keqing He, Chuqiao Kuang, Xiaoguang Li, and Junxian He. 2025.
\newblock Pushing test-time scaling limits of deep search with asymmetric
  verification.
\newblock \emph{arXiv preprint arXiv:2510.06135}.

\bibitem[{Zhou et~al.(2023)Zhou, Yan, Shlapentokh-Rothman, Wang, and
  Wang}]{zhou2023lats}
Andy Zhou, Kai Yan, Michal Shlapentokh-Rothman, Haohan Wang, and Yu-Xiong Wang.
  2023.
\newblock Language agent tree search unifies reasoning acting and planning in
  language models.
\newblock \emph{arXiv preprint arXiv:2310.04406}.

\bibitem[{Zhou et~al.(2026)Zhou, Zhou, Li, Lv, Si, Ye, and Lv}]{zhou2026seer}
Yuhao Zhou, Yang Zhou, Yuanxi Li, Jindi Lv, Dan Si, Qing Ye, and Jiancheng Lv.
  2026.
\newblock {Seer}: Guiding small deep-research agents with shared decision
  models.
\newblock \emph{arXiv preprint arXiv:2611.26423}.

\end{thebibliography}

\appendix
\raggedbottom
\renewcommand{\thetable}{\thesection\arabic{table}}

\FloatBarrier
\section*{Appendix}

\section{Every variant of every adaptive-beam family}
\label{app:A}
\setcounter{table}{0}

We compared four general approaches or `families' of adaptive beam search.

\textbf{Adaptive width.} The gap between the two largest clusters determines how many candidates to keep. When the gap reaches $\tau$, the turn is dominated by one cluster and the beam narrows. When the candidates disagree, it widens.
\begin{itemize}
\item \emph{Width-Halving} reduces the beam window from three to two after two consecutive dominated turns, and increases it to three again after two consecutive undominated ones.
\item \emph{Narrow-Start} starts at two candidates and moves between two and three on the same two-turn rule.
\item \emph{Width-Stepping} starts at three and moves the width by one, between two and three, at every turn.
\item \emph{Cluster-Keep} keeps three candidates, except on the turn that completes two consecutive dominated turns, where it keeps \textit{one per cluster}, without a cap.
\end{itemize}

\textbf{Consensus.} When one action dominates two consecutive turns (as in Adaptive width), the beam keeps only candidates that take that action.
\begin{itemize}
\item \emph{Consensus-Skip} keeps up to three members of the largest cluster after two consecutive dominated turns, and three candidates otherwise.
\end{itemize}

\textbf{Deduplication.} The beam keeps one representative per cluster of a random pool of 6 or 12 of the turn's candidates. Consequently, deduplication can run more trajectories than standard beam.
\begin{itemize}
\item \emph{Deduplicate-per-Cluster} keeps one representative per cluster.
\item \emph{Deduplicate-by-Variety} keeps as many as the pool's Vendi score, rounded up, with a floor of two.
\end{itemize}

\textbf{Diverse generation.} Instead of sampling a fixed number of candidates and pruning them, the turn samples until the pool holds enough distinct actions, and keeps one candidate per cluster, drawn at random within the cluster.
\begin{itemize}
\item \emph{Generate-to-Target} samples one candidate per trajectory in several rounds (maximum of five rounds) until the Vendi score reaches a target of 1.5. It then samples one representative per cluster, and continues with one to two trajectories per turn on average.
\item \emph{Generate-until-Saturated} samples in rounds until a round raises the Vendi score by less than 0.05, for at most four rounds.
\item \emph{Generate-per-Trajectory} draws each trajectory's children one at a time and stops at the first child that clusters with a kept one or raises the kept children's Vendi score by less than $\delta$, with at most four kept.
\item \emph{Branch-or-Keep} draws one child per trajectory, keeps a single candidate when all children fall in one cluster, and otherwise draws one more child per trajectory.
\end{itemize}

Every variant ends with one or more candidate answers and picks one by majority vote. Unless a table says \emph{own pick}, the pick is \emph{re-voted}: after the search, a majority vote over its finished candidates under one shared answer key, the option letter or the normalized final answer statement, replaces the search's in-run vote over full answer texts. Table~\ref{tab:A1} gives every variant's result on the development set.

\begin{table*}[tp]
\centering
\footnotesize
\setlength{\tabcolsep}{3pt}
\abfit{\abwD}{52.6}{Accuracy,}
\abfit{\abwE}{\textminus 0.7 [\textminus 2.1, +0.6]}{standard}
\abfit{\abwF}{1.00x}{standard}
\abfit{\abwG}{1.00x}{standard}
\begin{tabularx}{\textwidth}{@{}l>{\hsize=0.632\hsize\raggedright\arraybackslash}X>{\hsize=1.368\hsize\raggedright\arraybackslash}X>{\centering\arraybackslash}p{\abwD}>{\centering\arraybackslash}p{\abwE}>{\centering\arraybackslash}p{\abwF}>{\centering\arraybackslash}p{\abwG}@{}}
\toprule
Model & Family & Member (setting) & Accuracy, \% & Against standard beam, points [95\% CI] & Tokens vs standard beam, mean & Tokens vs standard beam, median prompt \\
\midrule
Qwen3.5-397B & reference & standard beam (fixed $w=3$, $k=4$) & 52.6 & -- & 1.00x & 1.00x \\
 & adaptive width & Width-Halving (a1 tau 0.3) & 51.9 & \textminus 0.7 [\textminus 2.1, +0.6] & 0.84x & 0.87x \\
 & adaptive width & Narrow-Start (a2 tau 0.45) & 51.0 & \textminus 1.6 [\textminus 3.0, \textminus 0.3] & 0.88x & 0.82x \\
 & adaptive width & Cluster-Keep (a3 tau 0.45) & 53.1 & +0.5 [\textminus 0.7, +1.6] & 0.97x & 0.97x \\
 & adaptive width & Width-Stepping (a4 tau 0.3) & 52.8 & +0.2 [\textminus 1.0, +1.5] & 0.83x & 0.77x \\
 & consensus & Consensus-Skip (b1 tau 0.3) & 51.4 & \textminus 1.2 [\textminus 2.6, +0.1] & 1.03x & 0.96x \\
 & deduplication & Deduplicate-per-Cluster (c1 cap 6) & 52.8 & +0.2 [\textminus 1.1, +1.5] & 1.07x & 0.73x \\
 & deduplication & Deduplicate-by-Variety (c2 cap 12) & 52.4 & \textminus 0.2 [\textminus 1.6, +1.2] & 1.51x & 1.12x \\
 & diverse generation & Generate-per-Trajectory (d1 delta 0.05) & 51.6 & \textminus 1.0 [\textminus 2.2, +0.3] & 0.60x & 0.51x \\
 & diverse generation & Generate-until-Saturated (d2) & 51.3 & \textminus 1.3 [\textminus 2.6, +0.0] & 0.53x & 0.31x \\
 & diverse generation & Generate-to-Target (d3 Vendi 1.5) & 52.4 & \textminus 0.2 [\textminus 1.6, +1.2] & 0.22x & 0.17x \\
 & diverse generation & Branch-or-Keep (d4 branching 2) & 52.0 & \textminus 0.7 [\textminus 2.1, +0.8] & 0.31x & 0.24x \\
 & control & single rollout & 50.4 & \textminus 2.2 [\textminus 3.8, \textminus 0.6] & 0.04x & 0.05x \\
 & control & standard beam ranked by perplexity & 52.3 & \textminus 0.3 [\textminus 1.7, +1.0] & 0.91x & 0.88x \\
 & control & random width & 51.9 & \textminus 0.7 [\textminus 2.0, +0.6] & 0.83x & 0.79x \\
\midrule
gpt-5.5 & reference & standard beam (fixed $w=3$, $k=4$) & 50.4 & -- & 1.00x & 1.00x \\
 & adaptive width & Width-Halving (a1 tau 0.45) & 50.4 & 0.0 [\textminus 1.3, +1.2] & 1.02x & 0.94x \\
 & adaptive width & Narrow-Start (a2 tau 0.45) & 50.3 & \textminus 0.1 [\textminus 1.4, +1.2] & 0.90x & 0.71x \\
 & adaptive width & Cluster-Keep (a3 tau 0.45) & 50.6 & +0.2 [\textminus 1.2, +1.6] & 1.02x & 0.94x \\
 & adaptive width & Width-Stepping (a4 tau 0.3) & 49.3 & \textminus 1.1 [\textminus 2.5, +0.1] & 0.93x & 0.75x \\
 & consensus & Consensus-Skip (b1 tau 0.3) & 50.6 & +0.2 [\textminus 1.1, +1.4] & 0.98x & 0.97x \\
 & deduplication & Deduplicate-per-Cluster (c1 cap 6) & 50.0 & \textminus 0.4 [\textminus 1.8, +1.0] & 1.69x & 0.62x \\
 & deduplication & Deduplicate-by-Variety (c2 cap 12) & 50.0 & \textminus 0.4 [\textminus 1.6, +0.8] & 2.96x & 1.02x \\
 & diverse generation & Generate-per-Trajectory (d1 delta 0.25) & 49.8 & \textminus 0.6 [\textminus 2.0, +0.7] & 0.75x & 0.42x \\
 & diverse generation & Generate-until-Saturated (d2) & 49.6 & \textminus 0.8 [\textminus 2.3, +0.6] & 0.65x & 0.21x \\
 & diverse generation & Generate-to-Target (d3 Vendi 1.5) & 49.8 & \textminus 0.6 [\textminus 2.1, +0.8] & 0.20x & 0.15x \\
 & diverse generation & Branch-or-Keep (d4 branching 2) & 49.2 & \textminus 1.2 [\textminus 2.7, +0.1] & 0.33x & 0.20x \\
 & control & single rollout & 49.2 & \textminus 1.2 [\textminus 2.6, +0.2] & 0.04x & 0.06x \\
 & control & random width & 50.2 & \textminus 0.2 [\textminus 1.6, +1.1] & 0.77x & 0.74x \\
\bottomrule
\end{tabularx}
\caption{Every adaptive-beam setting on the development set, 465 questions per model with five rollouts each, pooled over BrowseComp, HLE, GAIA and SimpleQA. Accuracy is pass@1, and tokens include cached prompt tokens.}
\label{tab:A1}
\end{table*}

\section{Experimental details}
\label{app:C}
\setcounter{table}{0}

\subsection{Question sets}
\label{app:C.0}

We use 1,000 HLE and 1,000 SimpleQA questions, 1,266 BrowseComp questions and the 165 GAIA validation questions. Table~\ref{tab:sets} gives the sets drawn from them, except the main-variant comparison set. The development set serves hyperparameter tuning and the choice of each family's variant. A second development set serves independent tests in other experiments. The main results use a test set of HLE and BrowseComp questions and a set of HLE questions from the middle and upper difficulty bands of Qwen3.5-397B's single-rollout history. Before this study, 588 of the test set's questions had served to tune Generate-to-Target's base settings, so we report the other 879 separately as never used in tuning. A further 465 questions serve the main-variant comparison. GAIA and SimpleQA runs use the 165 GAIA questions and a 100-question SimpleQA sample. Every variant works under the same step limit, 200 steps on BrowseComp, 50 on HLE and GAIA, and 25 on SimpleQA, and a question may run for at most 7,200 seconds on the two Qwen3.5 models and 3,600 seconds on gpt-5.5, and up to 14,400 seconds for some Qwen3.5-35B runs.

\begin{table*}[tp]
\centering
\small
\begin{tabular}{@{}lrrrrr@{}}
\toprule
Set & BrowseComp & HLE & GAIA & SimpleQA & Total \\
\midrule
Development set & 100 & 100 & 165 & 100 & 465 \\
Second development set & 200 & 200 & -- & 100 & 500 \\
Test set & 966 & 501 & -- & -- & 1,467 \\
\quad never used in tuning & 587 & 292 & -- & -- & 879 \\
HLE, middle and upper difficulty & -- & 199 & -- & -- & 199 \\
\bottomrule
\end{tabular}
\caption{Question sets. Test-set questions never used in tuning are those that did not serve to tune Generate-to-Target's base settings before this study.}
\label{tab:sets}
\end{table*}

\subsection{Tools}
\label{app:C.tools}

Every variant, model and benchmark gives the agent the same nine tools.

\begin{itemize}
\item \texttt{web\_search}: a web search for a query, which returns a list of results.
\item \texttt{visit\_page}: opens a URL in a text browser and returns the visible part of the page.
\item \texttt{page\_down} and \texttt{page\_up}: scroll the open page by one view.
\item \texttt{find\_on\_page\_ctrl\_f} and \texttt{find\_next}: search the open page for a string and move to the next match.
\item \texttt{find\_archived\_url}: returns the archived version of a URL closest to a given date.
\item \texttt{run\_code}: runs Python code and returns its output.
\item \texttt{visualizer}: answers a question about an image file by querying an external model, gpt-4o. It was offered in every run reported here.
\end{itemize}

\section{Standard beam ranked by perplexity}
\label{app:D}
\label{app:D.4}
\setcounter{table}{0}

Qwen3.5-397B runs on the self-hosted cluster and returns log-probabilities, so its standard beam can rank a turn's twelve candidates by perplexity instead of at random. Table~\ref{tab:Dppl} compares the two rankings. On the two development sets, re-voted under the shared answer key, ranking by perplexity is \textminus 0.1 points against ranking at random over 965 questions. Read under each search's own pick, the two development sets give \textminus 0.4 points. On the 587 never-tuned BrowseComp questions, ranking by perplexity is +4.1 points against ranking at random under each search's own pick, and +2.8 over the 407 of them on the shared agent version, about the size of the combined variant's lead over standard beam there. Ranking by perplexity spends about 0.9x of random ranking's tokens on every set.

\begin{table*}[tp]
\centering
\small
\setlength{\tabcolsep}{3pt}
\begin{tabular}{@{}llrccc@{}}
\toprule
Questions & Pick & n & Random, perplexity (\%) & Difference, points [95\% CI] & Tokens \\
\midrule
Development set & re-voted & 465 & 52.6, 52.3 & \textminus 0.3 [\textminus 1.7, +1.0] & 0.91x \\
Second development set, same version & re-voted & 500 & 49.9, 50.3 & +0.4 [\textminus 1.1, +1.9] & 0.92x \\
Both development sets & re-voted & 965 & 52.4, 52.3 & \textminus 0.1 [\textminus 1.1, +1.0] & 0.92x \\
Both development sets & own pick & 965 & 51.8, 51.4 & \textminus 0.4 [\textminus 1.5, +0.7] & 0.92x \\
\midrule
New questions & own pick & 2,466 & 48.0, 50.0 & +2.1 [+1.4, +2.7] & 0.90x \\
\quad never-tuned BrowseComp & own pick & 587 & 16.7, 20.7 & +4.1 [+2.6, +5.5] & 0.92x \\
New, BrowseComp and HLE, same version & own pick & 1,375 & 23.6, 26.5 & +2.9 [+1.3, +4.6] & 0.91x \\
\quad BrowseComp & own pick & 675 & 20.0, 23.5 & +3.5 [+1.1, +5.8] & 0.90x \\
\quad HLE & own pick & 700 & 27.1, 29.5 & +2.3 [\textminus 0.0, +4.7] & 0.91x \\
\quad never-tuned BrowseComp & own pick & 407 & 16.5, 19.3 & +2.8 [+0.2, +5.5] & 0.91x \\
\bottomrule
\end{tabular}
\caption{Standard beam ranked by perplexity against standard beam ranked at random, Qwen3.5-397B. Accuracy is pass@1, pooled with the benchmarks weighted equally; differences are paired per question, and new questions are those outside both development sets. gpt-5.5 has no perplexity-ranked runs, since it exposes no log-probabilities.}
\label{tab:Dppl}
\end{table*}

\section{The combined variant against the baselines}
\label{app:E}
\label{app:E.vals}
\setcounter{table}{0}

Table~\ref{tab:4} gives the values of Figure~\ref{fig:combbench}, with Generate-to-Target and verify-before-finish, and Table~\ref{tab:bonk} gives the values of Figure~\ref{fig:bonk}.

\begin{table*}[tp]
\centering
\scriptsize
\setlength{\tabcolsep}{2pt}
\abfit{\abwD}{\textbf{51.6}}{Accuracy}
\abfit{\abwE}{+15.3 [+10.5, +20.1]}{Against}
\abfit{\abwF}{+11.3 [+6.1, +16.3]}{standard}
\abfit{\abwG}{+10.0 [+4.7, +15.2]}{best-of-5}
\abfit{\abwH}{12.27M}{question}
\begin{tabularx}{\textwidth}{@{}l>{\hsize=0.857\hsize\raggedright\arraybackslash}X>{\hsize=1.143\hsize\raggedright\arraybackslash}X>{\centering\arraybackslash}p{\abwD}>{\centering\arraybackslash}p{\abwE}>{\centering\arraybackslash}p{\abwF}>{\centering\arraybackslash}p{\abwG}>{\centering\arraybackslash}p{\abwH}@{}}
\toprule
Model & Benchmark, questions & Variant & Accuracy & Against single rollout & Against standard beam & Against best-of-5 & Tokens per question \\
\midrule
Qwen3.5-397B & HLE, 199 & single rollout & 42.4 & -- & -- & -- & 0.20M \\
 &  & Generate-to-Target & 46.1 & +3.7 [+0.4, +7.0] & \textminus 0.5 [\textminus 4.4, +3.3] & +2.9 [\textminus 1.4, +7.3] & 0.92M \\
 &  & verify-before-finish & 50.8 & +8.5 [+5.8, +11.3] & +4.2 [+0.8, +7.5] & +7.7 [+3.9, +11.5] & 0.44M \\
 &  & combined & \textbf{51.6} & +9.2 [+5.9, +12.6] & +5.0 [+1.1, +8.9] & +8.5 [+4.2, +12.6] & 0.65M \\
 &  & best-of-5 & 43.1 & +0.8 [\textminus 1.9, +3.4] & -- & -- & 1.00M \\
 &  & standard beam & 46.6 & +4.2 [+1.3, +7.1] & -- & +3.5 [\textminus 0.2, +7.2] & 4.79M \\
\midrule
gpt-5.5 & HLE, 199 & single rollout & 27.3 & -- & -- & -- & 0.03M \\
 &  & Generate-to-Target & 27.1 & \textminus 0.1 [\textminus 2.7, +2.4] & \textminus 4.1 [\textminus 7.3, \textminus 1.0] & \textminus 2.8 [\textminus 6.6, +0.9] & 0.11M \\
 &  & verify-before-finish & 39.9 & +12.7 [+8.4, +17.0] & +8.7 [+3.8, +13.5] & +10.0 [+4.7, +15.2] & 0.07M \\
 &  & combined & \textbf{42.5} & +15.3 [+10.5, +20.1] & +11.3 [+6.1, +16.3] & +12.6 [+6.8, +18.2] & 0.11M \\
 &  & best-of-5 & 29.9 & +2.7 [+0.3, +5.1] & -- & -- & 0.15M \\
 &  & standard beam & 31.3 & +4.0 [+1.2, +6.8] & -- & +1.3 [\textminus 2.4, +5.2] & 0.72M \\
\midrule
Qwen3.5-397B & BrowseComp, 485 & single rollout & 21.5 & -- & -- & -- & 0.55M \\
 &  & Generate-to-Target & 23.4 & +1.9 [\textminus 0.1, +3.9] & \textminus 0.7 [\textminus 3.1, +1.6] & \textminus 1.3 [\textminus 3.7, +1.2] & 2.54M \\
 &  & verify-before-finish & 25.2 & +3.7 [+1.6, +5.8] & +1.1 [\textminus 1.3, +3.5] & +0.5 [\textminus 2.0, +3.1] & 1.06M \\
 &  & combined & \textbf{25.6} & +4.0 [+2.2, +5.9] & +1.4 [\textminus 0.8, +3.7] & +0.9 [\textminus 1.4, +3.1] & 1.78M \\
 &  & best-of-5 & 24.7 & +3.2 [+1.9, +4.5] & -- & -- & 2.77M \\
 &  & standard beam & 24.1 & +2.6 [+0.5, +4.7] & -- & \textminus 0.6 [\textminus 3.1, +1.9] & 12.27M \\
\midrule
gpt-5.5 & BrowseComp, 200 & single rollout & 23.5 & -- & -- & -- & 0.30M \\
 &  & Generate-to-Target & 23.3 & \textminus 0.2 [\textminus 3.0, +2.5] & \textminus 0.9 [\textminus 3.4, +1.5] & \textminus 3.8 [\textminus 7.3, \textminus 0.4] & 1.30M \\
 &  & verify-before-finish & 28.3 & +4.8 [+0.8, +8.9] & +4.2 [+0.2, +8.3] & +1.2 [\textminus 3.4, +5.8] & 0.48M \\
 &  & combined & \textbf{30.2} & +6.7 [+2.6, +10.7] & +6.0 [+2.0, +10.0] & +3.1 [\textminus 1.6, +7.6] & 0.73M \\
 &  & best-of-5 & 27.1 & +3.6 [+1.6, +5.7] & -- & -- & 1.52M \\
 &  & standard beam & 24.2 & +0.7 [\textminus 2.1, +3.4] & -- & \textminus 2.9 [\textminus 6.4, +0.5] & 6.97M \\
\midrule
Qwen3.5-397B & GAIA, 165 & single rollout & 57.7 & -- & -- & -- & 0.45M \\
 &  & Generate-to-Target & 59.8 & +2.1 [\textminus 0.2, +4.4] & +1.8 [\textminus 0.2, +4.0] & \textminus 1.8 [\textminus 4.7, +1.2] & 2.61M \\
 &  & verify-before-finish & 60.6 & +2.9 [\textminus 0.4, +6.3] & +2.7 [\textminus 1.0, +6.4] & \textminus 0.9 [\textminus 4.8, +3.1] & 0.80M \\
 &  & combined & \textbf{64.4} & +6.7 [+3.3, +10.3] & +6.5 [+3.2, +10.0] & +2.9 [\textminus 0.8, +6.8] & 1.40M \\
 &  & best-of-5 & 61.5 & +3.8 [+1.8, +5.9] & -- & -- & 2.25M \\
 &  & standard beam & 57.9 & +0.2 [\textminus 2.4, +2.8] & -- & \textminus 3.6 [\textminus 6.7, \textminus 0.6] & 10.75M \\
\midrule
gpt-5.5 & GAIA, 165 & single rollout & 56.4 & -- & -- & -- & 0.12M \\
 &  & Generate-to-Target & 58.8 & +2.4 [+0.1, +4.7] & +0.2 [\textminus 2.2, +2.5] & \textminus 0.5 [\textminus 3.6, +2.8] & 0.58M \\
 &  & verify-before-finish & 58.0 & +1.6 [\textminus 2.3, +5.4] & \textminus 0.6 [\textminus 4.8, +3.6] & \textminus 1.3 [\textminus 5.9, +3.4] & 0.20M \\
 &  & combined & \textbf{59.4} & +3.0 [\textminus 0.6, +6.6] & +0.8 [\textminus 2.5, +4.3] & +0.2 [\textminus 4.2, +4.7] & 0.37M \\
 &  & best-of-5 & 59.2 & +2.8 [+0.7, +5.0] & -- & -- & 0.61M \\
 &  & standard beam & 58.5 & +2.2 [\textminus 0.2, +4.6] & -- & \textminus 0.7 [\textminus 3.8, +2.5] & 2.84M \\
\midrule
Qwen3.5-397B & SimpleQA, 100 & single rollout & 94.8 & -- & -- & -- & 0.03M \\
 &  & Generate-to-Target & 95.4 & +0.6 [\textminus 0.6, +2.2] & 0.0 [\textminus 1.2, +1.6] & \textminus 0.1 [\textminus 1.4, +1.3] & 0.09M \\
 &  & verify-before-finish & 95.7 & +0.9 [\textminus 0.7, +2.7] & +0.3 [\textminus 1.1, +2.0] & +0.2 [\textminus 1.0, +1.5] & 0.09M \\
 &  & combined & \textbf{96.0} & +1.2 [\textminus 0.8, +3.6] & +0.6 [\textminus 1.1, +2.6] & +0.5 [\textminus 1.3, +2.5] & 0.12M \\
 &  & best-of-5 & 95.5 & +0.7 [\textminus 0.4, +2.2] & -- & -- & 0.15M \\
 &  & standard beam & 95.4 & +0.6 [\textminus 1.2, +2.6] & -- & \textminus 0.1 [\textminus 1.9, +1.6] & 0.51M \\
\midrule
gpt-5.5 & SimpleQA, 100 & single rollout & 93.6 & -- & -- & -- & 0.02M \\
 &  & Generate-to-Target & 94.0 & +0.4 [\textminus 1.6, +2.4] & +0.2 [\textminus 1.0, +1.6] & +0.8 [\textminus 1.4, +3.6] & 0.04M \\
 &  & verify-before-finish & 94.7 & +1.1 [\textminus 2.1, +4.4] & +0.9 [\textminus 2.1, +4.0] & +1.5 [\textminus 1.8, +5.0] & 0.07M \\
 &  & combined & \textbf{95.0} & +1.4 [\textminus 1.9, +4.9] & +1.2 [\textminus 1.6, +4.3] & +1.8 [\textminus 1.7, +5.6] & 0.09M \\
 &  & best-of-5 & 93.2 & \textminus 0.4 [\textminus 1.4, +0.4] & -- & -- & 0.11M \\
 &  & standard beam & 93.8 & +0.2 [\textminus 2.0, +2.4] & -- & +0.6 [\textminus 1.8, +3.2] & 0.34M \\
\bottomrule
\end{tabularx}
\caption{The single rollout, Generate-to-Target, verify-before-finish and the combined variant, with best-of-5 and standard beam, on the same questions per model and benchmark; bold marks the most accurate variant per block, and a dash a comparison with itself or one reported in another row.}
\label{tab:4}
\end{table*}

\begin{table*}[tp]
\centering
\footnotesize
\setlength{\tabcolsep}{3pt}
\abfit{\abwC}{+0.7 [\textminus 0.5, +2.0]}{$N = 5$}
\abfit{\abwD}{+0.6 [\textminus 0.6, +1.9]}{$N = 5$}
\abfit{\abwE}{\textminus 0.0 [\textminus 1.3, +1.3]}{$N = 5$}
\abfit{\abwF}{\textminus 0.5 [\textminus 1.9, +0.8]}{$N = 5$}
\abfit{\abwG}{\textminus 2.4 [\textminus 4.1, \textminus 0.7]}{$N = 5$}
\begin{tabular}{@{}lc>{\centering\arraybackslash}p{\abwC}>{\centering\arraybackslash}p{\abwD}>{\centering\arraybackslash}p{\abwE}>{\centering\arraybackslash}p{\abwF}>{\centering\arraybackslash}p{\abwG}@{}}
\toprule
Model & Questions & $N = 1$ & $N = 2$ & $N = 3$ & $N = 4$ & $N = 5$ \\
\midrule
Qwen3.5-397B & 949 & +0.7 [\textminus 0.5, +2.0]\newline 1.64x & +0.6 [\textminus 0.6, +1.9]\newline 0.82x & \textminus 0.0 [\textminus 1.3, +1.3]\newline 0.55x & \textminus 0.5 [\textminus 1.9, +0.8]\newline 0.41x & \textminus 1.0 [\textminus 2.4, +0.5]\newline 0.33x \\
\addlinespace
gpt-5.5 & 664 & +1.2 [\textminus 0.1, +2.5]\newline 1.57x & +0.9 [\textminus 0.4, +2.3]\newline 0.78x & \textminus 0.2 [\textminus 1.6, +1.2]\newline 0.52x & \textminus 1.2 [\textminus 2.7, +0.3]\newline 0.39x & \textminus 2.4 [\textminus 4.1, \textminus 0.7]\newline 0.31x \\
\addlinespace
Qwen3.5-35B & 565 & +0.3 [\textminus 1.1, +1.7]\newline 1.44x & +0.3 [\textminus 1.1, +1.7]\newline 0.72x & \textminus 0.1 [\textminus 1.6, +1.3]\newline 0.48x & \textminus 0.7 [\textminus 2.2, +0.9]\newline 0.36x & \textminus 1.3 [\textminus 2.9, +0.4]\newline 0.29x \\
\bottomrule
\end{tabular}
\caption{The combined variant minus best-of-$N$ with verification, pooled over the four benchmarks with equal weight: the difference in points with its 95\% bootstrap interval, paired per question, and below it the combined variant's tokens over best-of-$N$'s. Numbers plotted in Figure~\ref{fig:bonk}.}
\label{tab:bonk}
\end{table*}

\section{Branching Analysis}
\label{app:F}
\setcounter{table}{0}

\subsection{Candidate repetition}
\label{app:F.3}

Standard beam spends much of its budget on candidates that are duplicates. Before pruning, 57.9 percent of a turn's tool-call candidates repeat an earlier candidate of the same turn on Qwen3.5-397B's BrowseComp and 52.2 on HLE, and 37.2 and 51.2 on gpt-5.5's. Exact repeats, the same tool with identical arguments, are up to 25 percent of candidates. Most repeats are between children of one trajectory. Pairs with the same parent match up to 57 percent of cases, and pairs from different trajectories in up to 25 percent. Generate-to-Target shows less duplication than standard beam, paired by question: \textminus 32.7, \textminus 21.5, \textminus 17.2 and \textminus 7.9 points in the same order. By design, its kept candidates hold almost no repeats at a given turn, under 0.5 percent, against up to 41 percent among standard beam's kept candidates. 

\subsection{Branching of Generate-to-Target at tool calls}
\label{app:F.4}

\begin{figure*}[tp]
\centering
\includegraphics[width=\textwidth]{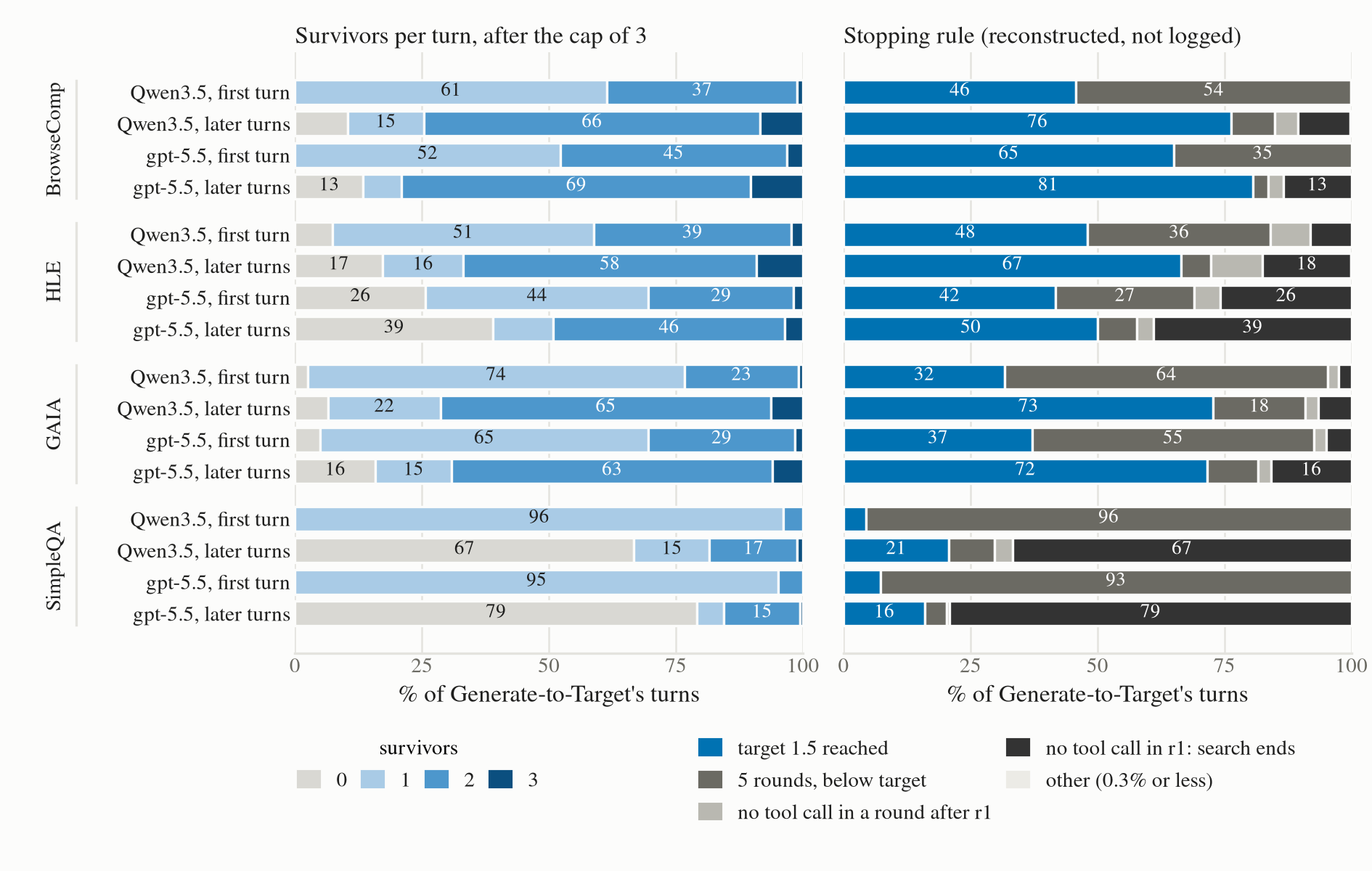}
\caption{Branches kept and stopping conditions for Generate-to-Target.
How many branches Generate-to-Target keeps per turn, after the cap of three, and why each turn stops, at the first turn and in later turns, on all local trees, with 0 when every branch answered.}
\label{fig:g2tclasses}
\end{figure*}

Generate-to-Target does not keep a fixed number of branches. At the first turn it has one parent and draws one tool call per round, so it keeps one branch when the model proposes the same call five times, or more if it proposes different candidates. On Qwen3.5-397B it keeps one branch at 61.5 percent of first turns on BrowseComp, 56.6 on HLE and 76.0 on GAIA. On gpt-5.5 the shares are 52.1, 59.3 and 68.0. In later turns it keeps two branches in up to 80 percent of the turns, one in up to 24 percent and three in up to 12 percent (Figure~\ref{fig:g2tclasses}). Overall, it draws about three candidates per turn, against standard beam's 11 to 12, and holds about 1.9 live branches. We found no visible difference between question types.

The branches it keeps are different by design. Within the kept candidates, 0.1 percent or fewer fall in one cluster or visit the same page, against up to 45 percent of standard beam's on BrowseComp, HLE and GAIA and nearly 80 percent on SimpleQA. Most of Generate-to-Target's kept pairs call the same tool with a different query, up to 86 percent on BrowseComp and HLE. Pairs that call different tools make up up to 28 percent there and about 50\% on GAIA.

Distinct branches change which answer is found, but this goes in both directions. Against standard beam, Generate-to-Target wins about as many questions as it loses, with a mean of \textminus 0.7 points on Qwen3.5-397B's BrowseComp. The combined variant moves this balance towards wins, for example reaching 67\% wins on gpt-5.5's HLE.

\textbf{Worked examples.} Each case gives its rule and base rate; questions are paraphrased and no answer is given. Pass@1 is listed for Generate-to-Target, standard beam, best-of-5 and the combined variant, in that order.

\begin{enumerate}
\item \emph{A distinct branch wins} (Generate-to-Target right while standard beam and best-of-5 are wrong, through a winning branch whose tool call no other method made; 2 of 246 Qwen3.5-397B BrowseComp questions, at most 1 per other cell). The question asks for the nickname of a founding figure of a well-known club. At turn 7, one Generate-to-Target branch searched for a specific candidate by name, while its sibling ran a generic search. Both standard-beam searches kept three paraphrases of the generic search at that turn and ended wrong. Only the named branch reached the answer. Pass@1: 1.00, 0.00, 0.20, 0.33.
\item \emph{Branching loses} (standard beam and best-of-5 right, Generate-to-Target wrong; 4 of 246). The question asks for a release date. Generate-to-Target's distinct branches kept reframing the search and ended asking for more detail instead of answering, while standard beam and three of five single rollouts settled early on the right date. Pass@1: 0.00, 1.00, 1.00, 1.00.
\item \emph{Duplicates waste standard beam's budget} (standard beam wrong with a duplicate pair among its kept candidates; 69 of 165 Qwen3.5-397B GAIA questions and 169 of 246 BrowseComp questions). The question asks for an article's edit count up to a date. One standard-beam search kept two or three copies of the same archived-page lookup on all 50 of its turns with two or more kept candidates, and ended on a wrong count. Pass@1: 0.60, 0.40, 1.00, 1.00.
\item \emph{Parallel rollouts repeat each other} (all five single rollouts open with one search cluster and best-of-5 is wrong; 7 of 72 Qwen3.5-397B HLE questions and 51 of 246 BrowseComp questions). The question asks for a numerical invariant from low-dimensional topology. All five rollouts opened with paraphrases of one search, and four ended on the same wrong value, which the vote then picked. Generate-to-Target's two kept branches approached the invariant from different descriptions, and both reached the right value. Pass@1: 1.00, 0.25, 0.00, 0.67.
\item \emph{The combined variant finds what the others miss} (the combined variant right while Generate-to-Target, standard beam and best-of-5 are wrong; 12 of 300 gpt-5.5 HLE development questions). The question is a multiple-choice optics question. Every other method converged on the same wrong option within two turns. The combined search ran one more turn, added a search on a different aspect of the setup, and changed to the right option. Pass@1: 0.00, 0.00, 0.00, 1.00, the last from one rollout.
\end{enumerate}

Examples 3 and 4 show the common cases. Example 1, a distinct branch that alone reaches the answer, is rare.

\subsection{History-aware deduplication}
\label{app:F.5}

Table~\ref{tab:past} gives the values behind Section~\ref{sec:past}. On the first development set, 42.0 percent of Qwen3.5-397B's standard-beam candidates repeat a candidate that another rollout of the same variant drew at an earlier turn, against 17.5 percent on gpt-5.5, pooled over the four benchmarks. Where both finish, permuted pairs share an answer in 61.6 percent of cases, against 71.3 for other pairs (Qwen3.5-397B, standard beam, first development set, 54 questions); dropping the later-drawn branch of each pair saves 1.3 percent of the tokens.

\begin{table*}[tp]
\centering
\footnotesize
\setlength{\tabcolsep}{2pt}
\begin{tabular}{@{}lllccccc@{}}
\toprule
Benchmark & Model & Variant & Within turn & Previous turn & Any earlier turn & Own trajectory & Within turn and past \\
\midrule
BrowseComp & Qwen3.5-397B & standard beam & 57.9 & 42.6 [40.9, 44.3] & 50.9 [49.1, 52.6] & 32.2 [30.5, 34.0] & 70.8 [69.8, 71.7] \\
 & & Generate-to-Target & 25.2 & 26.8 [25.3, 28.3] & 35.8 [34.1, 37.6] & 28.0 [26.4, 29.7] & 50.2 [48.8, 51.7] \\
 & & Branch-or-Keep & 34.5 & 33.0 [31.4, 34.6] & 41.5 [39.6, 43.4] & 30.8 [28.9, 32.6] & 56.3 [55.0, 57.6] \\
 & gpt-5.5 & standard beam & 37.2 & 13.8 [12.9, 14.8] & 23.3 [21.8, 24.9] & 4.1 [3.6, 4.6] & 44.4 [42.9, 45.9] \\
 & & Generate-to-Target & 20.1 & 4.8 [4.3, 5.3] & 8.9 [8.1, 9.9] & 3.0 [2.5, 3.4] & 27.0 [25.4, 28.7] \\
 & & Branch-or-Keep & 21.2 & 8.0 [7.3, 8.7] & 14.6 [13.4, 15.8] & 4.0 [3.5, 4.5] & 29.3 [28.0, 30.6] \\
\midrule
HLE & Qwen3.5-397B & standard beam & 52.2 & 33.4 [31.4, 35.3] & 40.3 [38.0, 42.5] & 24.2 [22.3, 26.1] & 63.1 [61.6, 64.7] \\
 & & Generate-to-Target & 31.1 & 19.2 [17.5, 20.9] & 25.6 [23.5, 27.7] & 19.0 [17.1, 20.9] & 47.0 [45.0, 48.9] \\
 & & Branch-or-Keep & 30.7 & 22.2 [20.4, 24.1] & 27.4 [25.2, 29.6] & 19.8 [17.8, 21.7] & 45.5 [43.7, 47.2] \\
 & gpt-5.5 & standard beam & 51.2 & 6.1 [4.8, 7.5] & 8.2 [6.4, 10.1] & 3.5 [2.4, 4.8] & 53.4 [50.9, 55.9] \\
 & & Generate-to-Target & 43.4 & 3.1 [2.2, 4.1] & 4.1 [2.9, 5.3] & 1.9 [1.1, 2.7] & 45.8 [42.5, 49.0] \\
 & & Branch-or-Keep & 31.4 & 4.3 [3.2, 5.5] & 5.6 [4.3, 7.1] & 2.9 [1.9, 4.0] & 34.5 [32.3, 36.7] \\
\bottomrule
\end{tabular}
\caption{Repetition of earlier candidates.
How often a turn's tool-call candidates repeat the past, in percent, \textbf{before pruning}, with 95\% bootstrap intervals over questions. Within turn: the share of candidates in a cluster with an earlier candidate of the same turn. Previous turn and any earlier turn: the share in one cluster with a candidate of the same tree drawn one turn earlier or at any earlier turn. Own trajectory: the share that repeat a call of their own trajectory. Within turn and past: the share that keeping one candidate per cluster removes after also removing candidates that repeat a candidate kept at an earlier turn.}
\label{tab:past}
\end{table*}

\section{Question types}
\label{app:I}
\label{app:I.5}
\setcounter{table}{0}

We split each benchmark by three question types. Difficulty bins questions by the model's own single-rollout pass rate before the comparison, hard below 0.1, middle from 0.1 to 0.9 and easy above 0.9, and a bin with fewer than 30 complete questions joins the middle bin. Task type separates GAIA's Level 1 from its Level 2 and 3 questions. Retrieval intensity splits questions at the other model's median number of web searches per single rollout. Table~\ref{tab:I5} lists every type in which Generate-to-Target leads the single rollout or best-of-5, on the main-variant sets and on the development sets. On GAIA both kinds of data use the same 165 questions, so their GAIA rows are not independent.

\begin{table*}[tp]
\centering
\small
\setlength{\tabcolsep}{3pt}
\abfit{\abwD}{246}{Questions}
\abfit{\abwF}{\textbf{+5.6 [+1.3, +10.0]}}{Against}
\abfit{\abwG}{\textminus 1.8 [\textminus 7.5, +3.7]}{best-of-5}
\begin{tabularx}{\textwidth}{@{}ll>{\hsize=0.857\hsize\raggedright\arraybackslash}X>{\centering\arraybackslash}p{\abwD}>{\hsize=1.143\hsize\raggedright\arraybackslash}X>{\centering\arraybackslash}p{\abwF}>{\centering\arraybackslash}p{\abwG}@{}}
\toprule
Model & Benchmark & Question type & Questions & Data and conditions & Against single rollout & Against best-of-5 \\
\midrule
Qwen3.5-397B & BrowseComp & hard & 246 & main-variant, period & \textbf{+2.6 [+0.7, +4.7]} & +2.2 [\textminus 0.2, +4.5] \\
 & BrowseComp & high retrieval & 232 & main-variant, period & \textbf{+3.3 [+0.5, +6.1]} & +0.8 [\textminus 2.7, +4.3] \\
 & HLE & middle & 166 & main-variant, both & \textbf{+4.2 [+0.3, +8.1]} & +3.9 [\textminus 1.2, +9.0] \\
 & GAIA & middle and easy & 122 & main-variant, neither & \textbf{+3.3 [+0.4, +6.3]} & \textminus 1.8 [\textminus 5.5, +2.0] \\
 & GAIA & Levels 2 and 3 & 112 & main-variant, neither & \textbf{+3.3 [+0.6, +6.2]} & \textminus 1.1 [\textminus 4.4, +2.2] \\
 & BrowseComp & middle and easy & 148 & development & \textbf{+5.6 [+1.3, +10.0]} & \textminus 1.8 [\textminus 7.5, +3.7] \\
 & BrowseComp & low retrieval & 160 & development & \textbf{+4.8 [+1.4, +8.4]} & +0.9 [\textminus 3.4, +5.2] \\
 & GAIA & middle and easy & 122 & development & \textbf{+3.2 [+0.3, +6.1]} & \textminus 2.7 [\textminus 6.1, +0.3] \\
 & GAIA & Levels 2 and 3 & 112 & development & \textbf{+3.2 [+0.5, +5.9]} & \textminus 2.2 [\textminus 4.9, +0.4] \\
 & SimpleQA & low retrieval & 615 & development & \textbf{+0.5 [+0.1, +1.0]} & +0.0 [\textminus 0.5, +0.6] \\
\midrule
gpt-5.5 & GAIA & hard & 41 & main-variant, neither & \textbf{+2.3 [+0.4, +4.9]} & \textbf{+3.7 [+0.9, +7.2]} \\
 & GAIA & Levels 2 and 3 & 112 & main-variant, neither & \textbf{+3.2 [+0.3, +6.1]} & +0.1 [\textminus 3.8, +4.1] \\
 & GAIA & hard & 40 & development & +1.6 [\textminus 0.4, +4.4] & \textbf{+3.0 [+0.4, +6.8]} \\
\midrule
Qwen3.5-35B & GAIA & Levels 2 and 3 & 112 & main-variant, version & \textbf{+4.6 [+0.9, +8.5]} & +0.5 [\textminus 4.3, +5.1] \\
\bottomrule
\end{tabularx}
\caption{Question types in which Generate-to-Target leads the single rollout or best-of-5, with whether the two sides differ in agent version, period, both or neither. Bold marks an interval above zero.}
\label{tab:I5}
\end{table*}

The same splits also show where Generate-to-Target falls behind best-of-5. On the main-variant sets this happens on Qwen3.5-397B's easy BrowseComp questions, \textminus 6.5, and on gpt-5.5's middle and easy BrowseComp questions, \textminus 8.7, and its easy GAIA questions, \textminus 4.7. All three fall in the easy or the middle and easy bins.

\end{document}